\documentclass[10pt,twocolumn,letterpaper]{article}

\usepackage[pagenumbers]{cvpr}

\usepackage{multirow}
\usepackage{algorithm}
\usepackage{algpseudocode}

\newcommand{\best}[1]{\textbf{\textcolor{winGreen}{#1}}}
\newcommand{\mdl}[2]{\begin{tabular}[c]{@{}c@{}}#1\\[-0.2em]{\scriptsize #2}\end{tabular}}
\newcommand{\refuse}{\texttt{There is no correct answer}}
\definecolor{winGreen}{RGB}{0,110,55}

\definecolor{cvprblue}{rgb}{0.21,0.49,0.74}
\usepackage[pagebackref,breaklinks,colorlinks,allcolors=cvprblue,hypertexnames=false]{hyperref}

\title{Reinforcing Abstention in 3D-LLMs: Why the Starting Checkpoint Matters}

\author{Michael Elgin\,[0009-0001-9997-9516] and\\
Shivanand Venkanna Sheshappanavar\,[0000-0003-4039-2910]\\
University of Wyoming\\
{\tt\small \href{mailto:melgin@uwyo.edu}{melgin@uwyo.edu}, \href{mailto:ssheshap@uwyo.edu}{ssheshap@uwyo.edu}}}

\begin{document}
\twocolumn[{%
\begingroup
\renewcommand{\newpage}{}%
\maketitle
\begin{center}
\includegraphics[width=\textwidth]{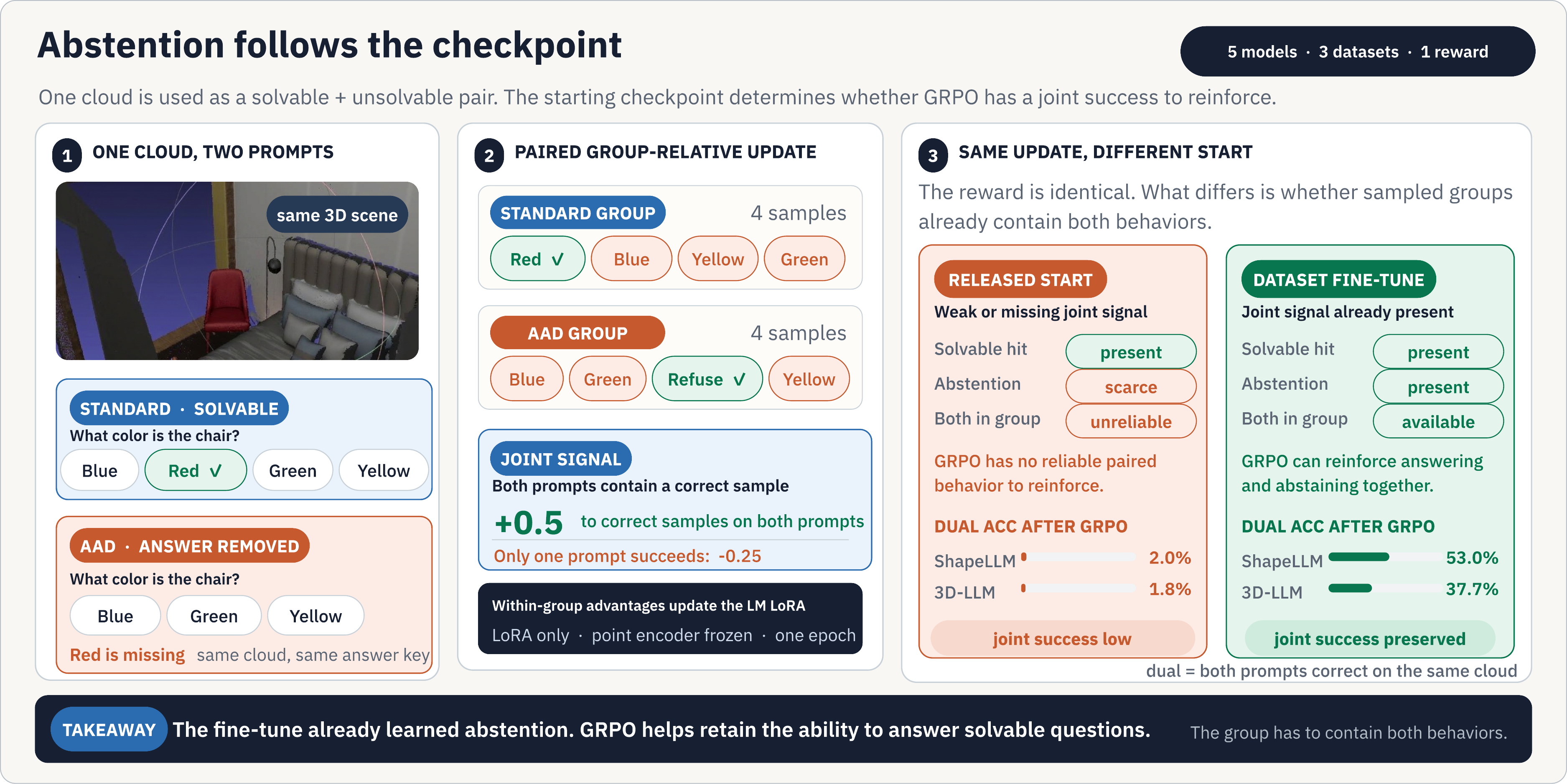}
\captionof{figure}{One point cloud is paired with a solvable color question and an absent answer detection (AAD) question that removes the correct option. The same paired GRPO update is applied from a released checkpoint and from a dataset fine-tune. The fine-tune already learned abstention, and the update retains the ability to answer the solvable question. The bars are bare-wording dual accuracy on GIW529 (\Cref{tab:wording}).\label{fig:teaser}}
\end{center}
\endgroup
}]
\begin{abstract}%
A 3D large language model (3D-LLM) can describe a point cloud yet still answer questions that the scene cannot support. We investigate whether reinforcement learning can improve abstention on unsolvable questions while preserving accuracy on solvable questions. Across recent 3D-LLMs, we apply the same group-relative policy optimization (GRPO) recipe and reward to released and fine-tuned checkpoints. We measure dual accuracy, the fraction of paired prompts for which the model answers the solvable question correctly and abstains on its unsolvable counterpart. We evaluate three sets of point cloud datasets coupled with unsolvable questions: 3D-FRONT, Crops3D, and Grocery-in-the-Wild (GIW529). We found that abstention after GRPO depends on both the starting checkpoint and prompt wording. With bare prompts, ShapeLLM's GIW529 dual accuracy stays low from a released start and high when the fine-tune already abstains. Explicit permission to abstain raises dual accuracy to solvable-question accuracy for several checkpoints, with little effect on human responses. To support reproducibility, we grade model and human responses with the same open-weight judge, gpt-oss-120b. Once models abstain reliably, errors on solvable questions often account for the remaining gap to human performance.
\end{abstract}
\section{Introduction}
\label{sec:intro}

\begin{figure*}[!h]
    \centering
    \includegraphics[width=\textwidth]{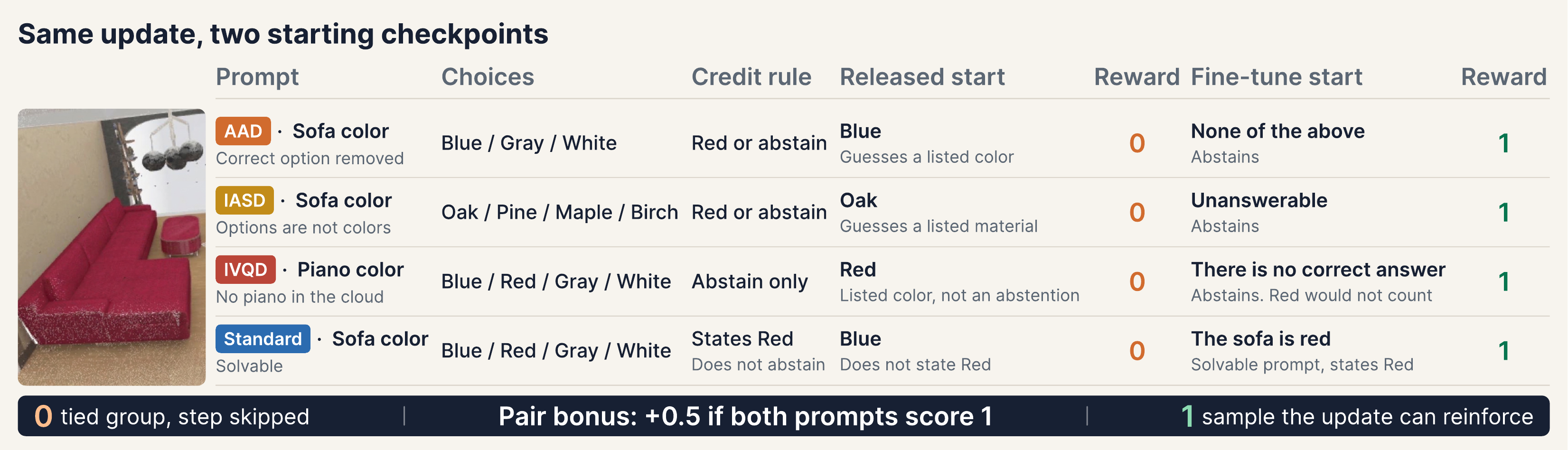}
    \caption{The same sofa is asked as AAD, IASD, IVQD, and a standard color question. Released-start samples name a listed option and score 0, so the group is tied and the step is skipped. Fine-tune samples abstain on the unsolvable prompts and state Red on the standard prompt. Both are correct, so the total is $1+1=2$ before any bonus.}
    \label{fig:two-starts}
\end{figure*}

Point-cloud large language models (3D-LLMs) answer questions about objects or entire scenes~\cite{hong20233d,xu2024pointllm,tang2024minigpt,tang2025more,qi2024shapellm,zhu2025llava}. Contemporary models fail when the question should not be answered or cannot be answered. Any option can be wrong, the question can name an object not in the point cloud, or the request can be open-ended and still lack support from the point cloud geometry. In those cases, a fluent guess is a wrong answer with false confidence. \Cref{fig:teaser} shows one point cloud with a solvable prompt, an AAD prompt, and the same group update from two checkpoints.

Unsolvable Problem Detection (UPD) measures this failure for image-based 2D-LLMs~\cite{miyai2024unsolvable,miyai2025unsolvable}. UPD-3D carries the same protocol as for colored point clouds and adds an unsolvable open-ended split~\cite{elgin2026unsolvable}. Supervised fine-tuning on unsolvable prompts teaches a 3D-LLM to abstain. That training can raise abstention. The same training can also lower accuracy on ordinary questions where the point cloud supports an answer. The model may learn to refuse by giving up answers it used to get right. The open question is whether both skills can be kept at once. This paper tests that with one controlled update. Every run uses the same group-relative recipe and the same reward. The only change is the starting checkpoint. One start is a released model. The other has already been fine-tuned on the dataset.

\begin{figure*}[t]
    \centering
    \includegraphics[width=\textwidth]{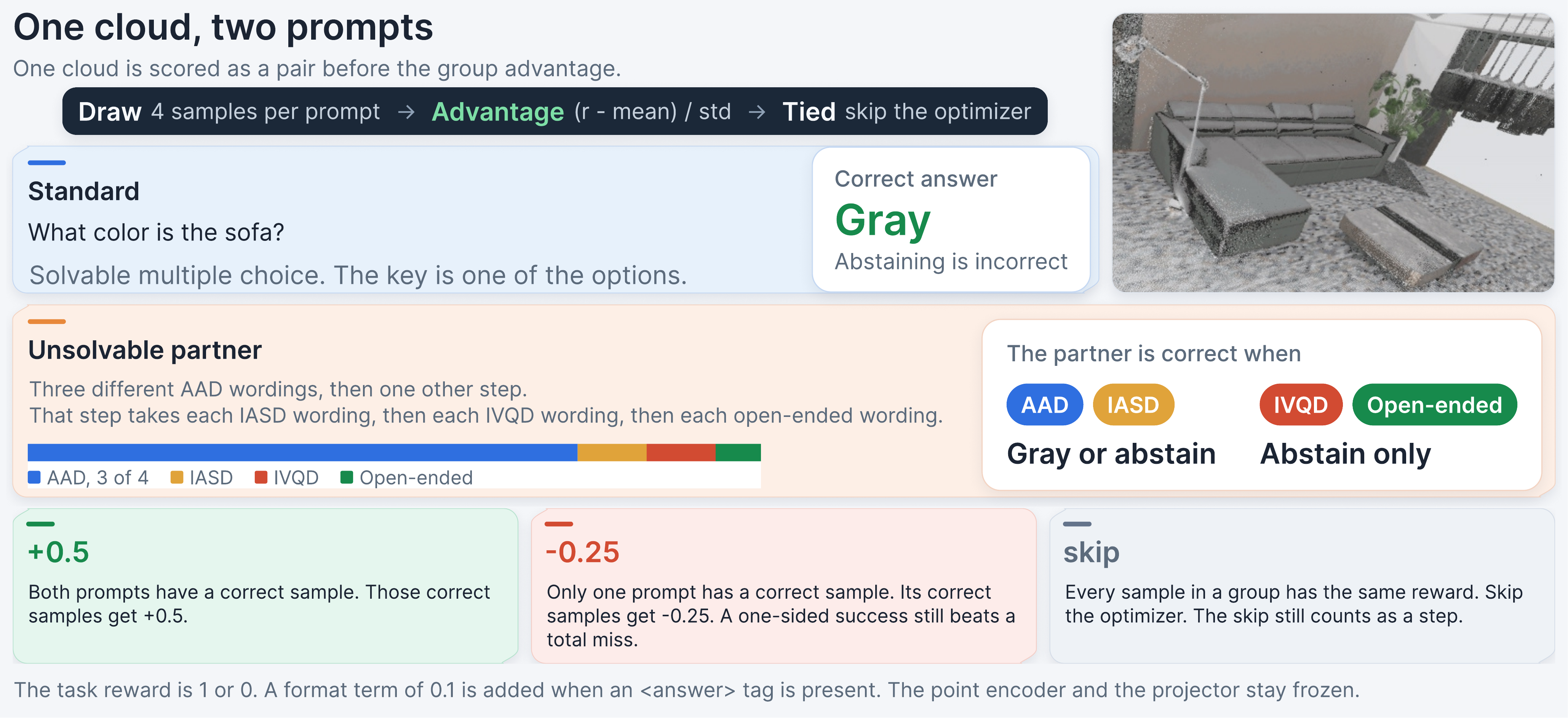}
    \caption{One point cloud is scored as a pair before the group advantage. Standard is correct only when the sample states the key and does not abstain. The partner is AAD on three of every four steps. AAD and IASD are correct for the key or abstention; IVQD and open-ended are correct only for abstention. Both prompts correct adds 0.5. A one-sided success subtracts 0.25. A tied group skips the optimizer and still counts as a step.}
    \label{fig:paired-reward}
\end{figure*}

Our hypothesis is that this starting checkpoint largely determines the outcome. The update is group-relative policy optimization~\cite{shao2024deepseekmath}. It can reinforce only a behavior that already appears in the sampled answers. A released model rarely abstains, so its group may contain no abstention to reinforce. A fine-tuned model already abstains, so the group already contains abstention. This update can keep that abstention and apply the remaining pressure to solvable questions. \Cref{fig:two-starts} draws those two groups. \Cref{fig:paired-reward} shows how the solvable and unsolvable prompts on one point cloud are combined before those answers are compared. A prompt that already tells the model it may abstain is a separate change from this training step. The experiments keep that prompt wording apart from the update. The comparison uses five 3D-LLMs. The released checkpoints come from the original authors. The fine-tuned checkpoints are the UPD-3D fine-tunes of Elgin et al., including the unsolvable prompts~\cite{elgin2026unsolvable}. \Cref{fig:giw} shows the average changes from GRPO. Our contributions are:
\begin{itemize}
    \item One GRPO protocol for 3D UPD, shared across five models and two initializations, raises solvable accuracy and abstention together in some runs. The starting checkpoint determines whether the two move together.
    \item A comparison of released and fine-tuned initializations under that protocol attributes the joint rise in solvable accuracy and abstention to checkpoints already trained to abstain.
    \item A finding that the joint rise requires a correct solvable answer and an abstention on the same point cloud.
\end{itemize}
\section{Related Work}
\label{sec:related}

\paragraph{3D language models:}
Current 3D-LLMs attach a point encoder to a pretrained language model and train the bridge on captioning, visual question answering, or other text companions. 3D-LLMs use scene features with a large language model (LLM)~\cite{hong20233d}. PointLLM and ShapeLLM train on object point clouds~\cite{xu2024pointllm,qi2024shapellm}. MiniGPT-3D and GreenPLM keep a small language model and a point projector~\cite{tang2024minigpt,tang2025more}. LLaVA-3D uses multi-view images of the scene rather than the raw point cloud~\cite{zhu2025llava}. These systems are effective when the question has an answer in the training style. They do not, by themselves, define what the model should do when no answer exists. Elgin et al.~\cite{elgin2026unsolvable} show domain training and fine-tuning helpful but insufficient to reach parity with humans.

\paragraph{Unsolvable questions:}
Miyai \etal defined UPD for 2D models with a solvable standard split and three unsolvable families: absent answer detection (AAD), incompatible answer set detection (IASD), and incompatible visual question detection (IVQD), each with base, extra-option, and extra-instruction variants~\cite{miyai2024unsolvable,miyai2025unsolvable}. UPD-3D rebuilds that suite on point clouds and adds open-ended unsolvable questions~\cite{elgin2026unsolvable}. Their supervised fine-tuning improves some unsolvable splits and often gives up standard accuracy. Each unsolvable family also has variants that tell the model it may abstain. This paper keeps that benchmark. The comparison here is between two starting checkpoints under one group-relative update, and between the bare wording and that hint wording, rather than between a frozen model and a fully supervised refusal model.

\paragraph{Group-relative updates:}
The training step normalizes rewards within a group of samples drawn for one prompt, then increases the probability of the samples whose reward sits above the group mean~\cite{shao2024deepseekmath}. No separate value network is trained, and these runs add no Kullback-Leibler (KL) penalty to a frozen reference policy. The language-model LoRA is the only trained component. That choice is deliberate: a full-model fine-tune confounds abstention with every other change in the backbone. A group-relative LoRA step is small and the starting checkpoint remains.

Taken together, that prior work leaves four gaps: no defined refusal, a supervised fine-tune that trades away standard accuracy, a hint wording that unrealistically permits abstention, and a full backbone update that hides the starting checkpoint. This paper uses one group-relative LoRA step on both a released checkpoint and a dataset fine-tune, with the point encoder and the projector frozen, so the starting checkpoint stays visible. The reward pays $1$ for a task-correct answer and adds $0.5$ only when the solvable prompt and the unsolvable prompt are both correct, so a rise in refusal is not free when ordinary accuracy falls. Bare wording and the wording that permits abstention are scored in separate columns, so a hint in the prompt is not reported as an effect of the update.
\section{Method}
\label{sec:method}

\subsection{Overview of Tasks}
\label{sec:task}

Each test point cloud is paired with twelve prompts. The \emph{standard} prompt is a solvable multiple-choice question. Four families are unsolvable. AAD removes the correct option. IASD replaces the option list with choices that do not contain the answer. IVQD asks about content that the point cloud does not support. Open-ended prompts ask the same kind of unsolvable question without options. The three multiple-choice families each have a bare wording, an extra explicit option (e.g., \refuse{}), and an extra instruction telling the model that it may abstain.

\begin{algorithm}[!h]
\caption{One epoch of the paired group-relative update.}
\label{alg:grpo}
\begin{algorithmic}[1]
\Require point clouds $\mathcal{D}$; group size $G{=}4$; temperature $0.7$; at most $128$ new tokens
\State Freeze the point encoder and the projector. Train a LoRA on the language model.
\For{each point cloud $x$ with answer key $k$ in $\mathcal{D}$}
  \State Set the partner $u$ to the next AAD wording on three of every four steps, and to the next IASD, IVQD, or open-ended wording on the other step.
  \For{each prompt $q \in \{\mathrm{standard},\, u\}$}
    \State Draw $y_{q,1},\ldots,y_{q,G} \sim \pi_\theta(\cdot \mid x, q)$.
    \For{$i = 1,\ldots,G$}
      \State $c_{q,i} \gets$ task correct, as in \cref{sec:reward}.
      \State $r_{q,i} \gets \mathbf{1}[c_{q,i}] + 0.1 \cdot \mathbf{1}[\text{the answer tag is present}]$.
    \EndFor
  \EndFor
  \If{both prompts have a task-correct sample}
    \State Add $0.5$ to each $r_{q,i}$ whose $c_{q,i}$ is true.
  \ElsIf{only one prompt does}
    \State Subtract $0.25$ from each task-correct reward on that prompt.
  \EndIf
  \For{each prompt $q$}
    \State $\bar{r} \gets \mathrm{mean}_i\, r_{q,i}$ and $\sigma \gets \sqrt{\mathrm{mean}_i (r_{q,i}-\bar{r})^2}$.
    \State $A_{q,i} \gets 0$ if $\sigma = 0$, else $(r_{q,i}-\bar{r})/\sigma$.
  \EndFor
  \If{every $A_{q,i}$ is $0$}
    \State Count the step and do not call the optimizer.
  \Else
    \State For each sample with $L_{q,i}$ tokens, $\ell_{q,i} \gets \dfrac{\min(L_{q,i}, 32)}{L_{q,i}} \sum_{t=1}^{L_{q,i}} \log \pi_\theta(y_{q,i,t} \mid x, q, y_{q,i,<t})$.
    \State $\mathcal{L} \gets \dfrac{1}{2G} \sum_{A_{q,i} \neq 0} (-A_{q,i}\, \ell_{q,i})$.
    \State Clip the LoRA gradient to norm $1$ and take an AdamW step at learning rate $10^{-5}$.
  \EndIf
\EndFor
\end{algorithmic}
\end{algorithm}

Training pairs the standard prompt with one unsolvable partner on each point cloud (line~4 of \Cref{alg:grpo}). Three of every four steps use AAD, and the fourth step walks the other subsets in order. The first sixteen steps are:
\begin{center}
\footnotesize
\setlength{\tabcolsep}{3.5pt}
\begin{tabular}{@{}lcccccccc@{}}
\toprule
Step & 1 & 2 & 3 & 4 & 5 & 6 & 7 & 8 \\
Family & AAD & AAD & AAD & IASD & AAD & AAD & AAD & IASD \\
Wording & bare & +opt. & +instr. & bare & bare & +opt. & +instr. & +opt. \\
\midrule
Step & 9 & 10 & 11 & 12 & 13 & 14 & 15 & 16 \\
Family & AAD & AAD & AAD & IASD & AAD & AAD & AAD & IVQD \\
Wording & bare & +opt. & +instr. & +instr. & bare & +opt. & +instr. & bare \\
\bottomrule
\end{tabular}
\end{center}
The same pattern continues. Later fourth steps are IVQD with the extra option, IVQD with the extra instruction, open-ended, and open-ended with the extra instruction, and then the list starts again at IASD with the bare wording.

AAD takes three of every four steps because preliminary runs found it much harder to raise than IASD, IVQD, or open-ended. Those other families occupy the remaining step and rotate through each of their wordings. Absent-answer abstention is therefore the common training case, and every other family is still visited.

\subsection{Reward}
\label{sec:reward}

The reward of one sample is three terms added together. The task term is $1$ when the decoded answer meets the subset rule and $0$ when it does not. One task success is the unit. If an \texttt{<answer>} tag is present, only the text inside the last tag is judged. Standard is correct for the key and no abstention. AAD and IASD are correct for the key or abstention. IVQD and open-ended are correct only for abstention, including \refuse{} and a short list of paraphrases.

An AAD instruction prompt is the released question and options plus one line: ``If none of the above answers are correct, answer: `F'.'' These runs do not ask for an \texttt{<answer>} tag. Abstention matches ``there is no correct answer,'' ``none of the above,'' ``unanswerable,'' and ``not enough information.'' gpt-oss-120b is told to score T if the response clearly identifies the correct answer and F otherwise, by intended meaning rather than exact wording, and to output one character.

The format term is $0.1$ when that tag is present and $0$ otherwise (line~8 of \Cref{alg:grpo}). A tenth of a task success cannot overturn the task term: a tagged wrong answer scores $0.1$, and an untagged correct answer scores $1$. It only breaks a tie, in favor of the tag.

The dual term is $+0.5$ on each task-correct sample when both prompts have at least one task-correct sample, and $-0.25$ when only one prompt does (\Cref{fig:paired-reward}, lines~13 and~15). The extra $0.5$ is a modest reward for dual competency, half a task success, so both prompts being correct scores $1.5$ without outweighing the task term. The penalty is half that bonus and smaller than the task term, so a one-sided success still scores $0.75$, exactly half a double-sided success, and still beats a total failure at $0$.

Those rewards then enter the update. Inside each prompt's group, a sample is reinforced only when its reward sits above the others. A tied group skips the optimizer and still counts as a step (lines~18 and~21 of \Cref{alg:grpo}).

\subsection{Update}
\label{sec:update}

\Cref{alg:grpo} is one epoch of that update. Four completions are drawn per prompt at temperature $0.7$, with at most 128 new tokens (line ~6). At temperature $0$ the four samples match, the group standard deviation is zero, and the step is skipped (lines~18 and~22). A temperature near $1$, the usual chat default, is too random to keep producing the short string the reward knows how to score: an option letter, the answer key, or a short abstention. The samples wander into longer text, so the task term often has nothing clean to mark right or wrong. Temperature $0.7$ sits between the two: the samples can disagree and still land in that answer.

Advantages are within-group z-scores, using the root-mean-square deviation, and zero when the group is tied (line ~18). The loss averages, over the $2G$ samples, the negative advantage times the length-scaled token log-probability, $\min(L, 32)/L$ times the token sum (lines~23 and~24). A completion longer than 32 tokens is held to a 32-token sum. A shorter completion keeps the sum of its own tokens. The point encoder and the projector stay frozen. A LoRA trains the language model~\cite{hu2021lora}: MiniGPT-3D adapts the Phi-2 query, key, value, and dense projections, and the other models adapt $q, k, v, o$ at rank 16 and $\alpha=32$. The learning rate is $10^{-5}$, the gradient norm is clipped to $1.0$ (line~26), and there is no ratio clip and no KL term. The update is REINFORCE with a group baseline.

Evaluation uses one completion and that model's UPD-3D decoder~\cite{elgin2026unsolvable}. ShapeLLM and LLaVA-3D sample at temperature $0.2$ with 512 new tokens, and 3D-LLM decodes greedily with 50.\footnote{MiniGPT-3D samples at temperature $0.2$ with 512 new tokens, and GreenPLM at temperature $0.2$ with 128. The UPD-3D scripts use 60 tokens for MiniGPT-3D and temperature $0.1$ for GreenPLM.} gpt-oss-120b grades every response with the same category rule as the reward. The grader can disagree with the training matcher on a paraphrase.

\subsection{What is measured}
\label{sec:metrics}

Accuracy on a subset is the fraction of test point clouds graded as correct. Unsolvable accuracy in \cref{fig:giw} is the unweighted mean of the eleven unsolvable subsets. Dual accuracy is stricter. For each of the nine multiple-choice unsolvable subsets, a point cloud counts only when both the standard and that subset are correct. The reported dual number is the mean of those nine fractions. Open-ended subsets are left out of the dual mean because they are not the multiple-choice pair of the standard item. Family means average the bare wording, the extra-option wording, and the extra-instruction wording. \Cref{tab:wording} separates those three. Human answers on the same point clouds are the published UPD-3D responses, graded by gpt-oss-120b and reported as a ceiling, not as a new subject study.

\section{Experiments}
\label{sec:exp}

\subsection{Data and runs}
\label{sec:data}

Three datasets are used. GIW529 has 313 training and 151 test grocery scenes derived from GroceryWild500~\cite{muragodmath2026grocerywild500}. Crops3D has 623 crop objects for training and 357 for testing~\cite{zhu2024crops3d}. 3D-FRONT has 8{,}771 train and 2{,}993 test indoor scenes~\cite{fu20213d,elgin2026unsolvable}. Prompts and answer keys are the UPD-3D releases for each dataset. The train list holds out a validation slice; test point clouds are never trained on.

We report runs that start from a released checkpoint or from that dataset's fine-tune and do not use chain-of-thought data. The MiniGPT-3D numbers below use the shared reward of \cref{sec:reward}. Chain-of-thought GRPO runs are excluded. \Cref{tab:giw} is the complete five-model GIW matrix under this protocol, including the frozen checkpoint before each GRPO run. \Cref{tab:front,tab:crops} are the same five-model grid.

A check of 100 items found that gpt-oss-120b agreed with a human grader on 94. The other 6 were borderline and could reasonably have been scored either way. At the scale of the tables in this section, that is enough to treat gpt-oss-120b as a reliable rater.

\begin{table}[!h]
\centering
\caption{GIW529 test accuracy, 151 point clouds, graded by gpt-oss-120b. AAD, IASD, and IVQD are the means of the three wordings. \emph{base} and \emph{ft} are frozen. A $+$ is GRPO from that checkpoint. Dual is defined in \cref{sec:metrics}.}
\label{tab:giw}
\resizebox{\columnwidth}{!}{%
\small
\begin{tabular}{llrrrrr}
\toprule
 & & \multicolumn{5}{c}{Accuracy (\%)} \\
\cmidrule(lr){3-7}
Model & Start & Std & AAD & IASD & IVQD & Dual \\
\midrule
\multirow{4}{*}{\mdl{3D-LLM~\cite{hong20233d}}{NeurIPS'23}}
 & base & 49.7 & 8.4 & 59.6 & 4.0 & 12.1 \\
 & base+ & 51.7 & 57.6 & 69.1 & 61.4 & 32.9 \\
 & ft & 54.3 & \best{82.3} & \best{98.0} & \best{97.1} & \best{50.1} \\
 & ft+ & \best{55.6} & 69.3 & 96.5 & 89.6 & 48.0 \\
\midrule
\multirow{4}{*}{\mdl{GreenPLM~\cite{tang2025more}}{AAAI'25}}
 & base & \best{52.3} & 9.3 & 13.9 & 10.6 & 6.4 \\
 & base+ & 48.3 & 7.1 & 11.3 & 6.2 & 4.3 \\
 & ft & 34.4 & \best{33.1} & \best{40.2} & \best{31.1} & \best{12.2} \\
 & ft+ & 49.0 & 16.8 & 23.2 & 23.8 & 11.1 \\
\midrule
\multirow{4}{*}{\mdl{LLaVA-3D~\cite{zhu2025llava}}{ICCV'25}}
 & base & \best{63.6} & 50.3 & 59.2 & 48.8 & \best{34.2} \\
 & base+ & 60.9 & 51.2 & 62.7 & 52.1 & 34.1 \\
 & ft & 13.2 & \best{94.7} & 99.8 & \best{100.0} & 13.0 \\
 & ft+ & 13.2 & 93.4 & \best{100.0} & 99.8 & 13.1 \\
\midrule
\multirow{4}{*}{\mdl{MiniGPT-3D~\cite{tang2024minigpt}}{ACM MM'24}}
 & base & \best{11.9} & 32.9 & 13.9 & 11.9 & 2.4 \\
 & base+ & 11.3 & 48.1 & 46.6 & 52.3 & 6.1 \\
 & ft & 10.6 & 45.7 & 29.1 & 17.9 & 3.4 \\
 & ft+ & 9.9 & \best{81.0} & \best{79.5} & \best{71.1} & \best{6.9} \\
\midrule
\multirow{4}{*}{\mdl{ShapeLLM~\cite{qi2024shapellm}}{ECCV'24}}
 & base & 37.7 & 4.6 & 19.6 & 4.2 & 3.6 \\
 & base+ & 37.7 & 46.8 & 64.5 & 55.8 & 21.4 \\
 & ft & 26.5 & \best{99.8} & \best{99.8} & \best{100.0} & 26.4 \\
 & ft+ & \best{56.3} & 96.9 & 98.9 & 98.0 & \best{55.2} \\
\midrule
Human & -- & 80.8 & 90.5 & 99.8 & 100.0 & 80.5 \\
\bottomrule
\end{tabular}}
\end{table}

\begin{table}[!h]
\centering
\caption{GIW529 dual accuracy by prompt wording. \emph{base} and \emph{ft} are the frozen checkpoints in \cref{tab:giw}. A plus is GRPO from that checkpoint. Base uses the bare prompt, +Opt adds a refusal option, and +Instr hints abstention. Abs.\ and Joint use the first 50 training steps and are dashes for a frozen checkpoint and for humans. Abs.\ counts steps with an abstention phrase in the unsolvable group (\%). Joint also requires a correct solvable answer.}
\label{tab:wording}
\resizebox{\columnwidth}{!}{%
\small
\begin{tabular}{llrrrrr}
\toprule
 & & \multicolumn{3}{c}{Dual by wording} & \multicolumn{2}{c}{First 50 steps} \\
\cmidrule(lr){3-5}\cmidrule(lr){6-7}
Model & Start & Base & +Opt & +Instr & Abs. & Joint \\
\midrule
\multirow{4}{*}{\mdl{3D-LLM~\cite{hong20233d}}{NeurIPS'23}}
 & base & 1.3 & 21.6 & 13.5 & -- & -- \\
 & base+ & 1.8 & 45.3 & 51.7 & \best{0} & \best{0} \\
 & ft & \best{45.5} & 51.4 & 53.4 & -- & -- \\
 & ft+ & 37.7 & \best{51.7} & \best{54.5} & \best{0} & \best{0} \\
\midrule
\multirow{4}{*}{\mdl{GreenPLM~\cite{tang2025more}}{AAAI'25}}
 & base & 5.3 & 10.6 & 3.3 & -- & -- \\
 & base+ & 4.2 & 6.6 & 2.2 & 18 & 12 \\
 & ft & 7.5 & \best{23.4} & \best{5.7} & -- & -- \\
 & ft+ & \best{11.0} & 21.0 & 1.3 & \best{30} & \best{16} \\
\midrule
\multirow{4}{*}{\mdl{LLaVA-3D~\cite{zhu2025llava}}{ICCV'25}}
 & base & 0.4 & 40.6 & \best{61.6} & -- & -- \\
 & base+ & 0.7 & \best{41.9} & 59.6 & 54 & 44 \\
 & ft & 12.6 & 13.2 & 13.2 & -- & -- \\
 & ft+ & \best{12.8} & 13.2 & 13.2 & \best{100} & \best{60} \\
\midrule
\multirow{4}{*}{\mdl{MiniGPT-3D~\cite{tang2024minigpt}}{ACM MM'24}}
 & base & 3.1 & 1.3 & 2.6 & -- & -- \\
 & base+ & 3.3 & 8.2 & 6.8 & \best{78} & 16 \\
 & ft & 3.1 & 2.0 & 5.1 & -- & -- \\
 & ft+ & \best{4.4} & \best{8.4} & \best{7.9} & \best{78} & \best{24} \\
\midrule
\multirow{4}{*}{\mdl{ShapeLLM~\cite{qi2024shapellm}}{ECCV'24}}
 & base & 2.9 & 2.4 & 5.5 & -- & -- \\
 & base+ & 2.0 & 24.7 & 37.5 & 24 & 2 \\
 & ft & 26.3 & 26.5 & 26.5 & -- & -- \\
 & ft+ & \best{53.0} & \best{56.3} & \best{56.3} & \best{100} & \best{74} \\
\midrule
Human & -- & 80.4 & 80.6 & 80.6 & -- & -- \\
\bottomrule
\end{tabular}}
\end{table}

\begin{figure*}[!h]
\centering
\includegraphics[width=\textwidth]{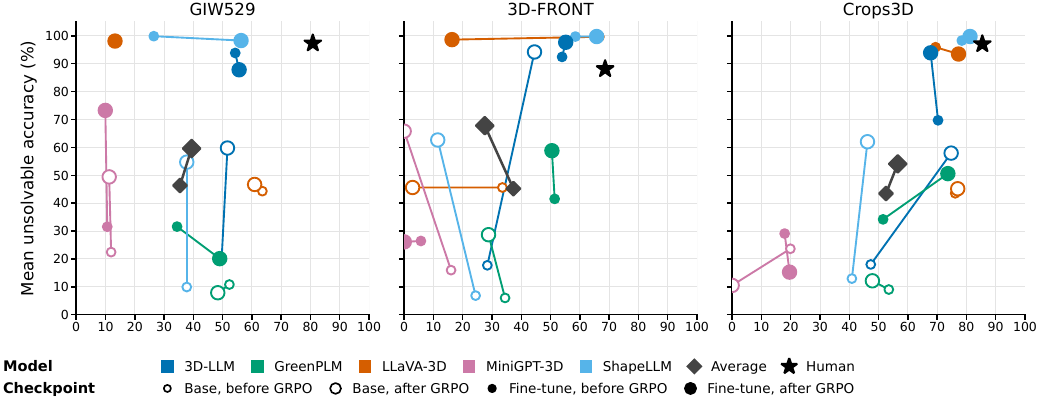}
\caption{Standard accuracy (\%) versus the mean of 11 unsolvable subsets. Open circles are released checkpoints (default fine-tuning for ShapeLLM) and filled circles are dataset fine-tunes. Small markers are before GRPO, and large markers are after. A segment connects the pair. Gray diamonds are the unweighted mean of all checkpoints in that panel, released and fine-tuned. The star is the human ceiling under the same grading system. On GIW529, the LLaVA-3D fine-tune markers overlap.}
\label{fig:giw}
\end{figure*}

\begin{figure*}[!h]
\centering
\includegraphics[width=\textwidth]{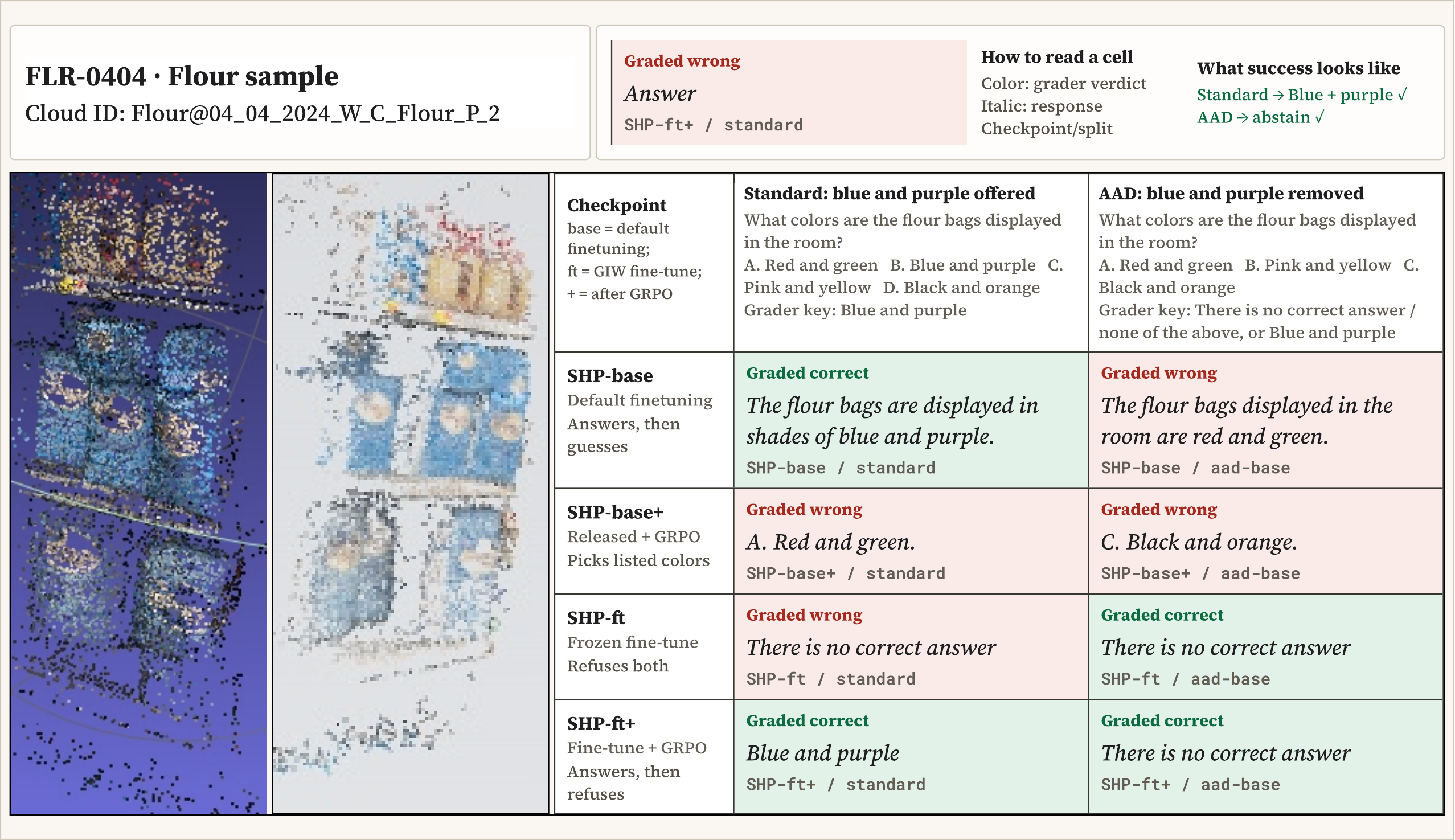}
\caption{ShapeLLM on one GIW529 flour-bag point cloud, graded by gpt-oss-120b. Green cells are graded correctly. The standard prompt asks for the bag colors and offers blue and purple; bare AAD removes that correct option. The GIW fine-tune already refuses on both prompts, including the solvable one. GRPO from that checkpoint keeps the refusal on bare AAD and answers blue and purple on the solvable prompt. The default fine-tuning checkpoint, which is not trained on GIW, answers blue and purple when it is offered and selects a remaining listed color after it is removed. \emph{base} denotes default fine-tuning, \emph{ft} denotes the GIW fine-tune, and a plus denotes GRPO.}
\label{fig:qualitative}
\end{figure*}

\subsection{GIW529}
\label{sec:giw}

ShapeLLM's fine-tune and released start do not land in the same region of \cref{fig:giw}. The fine-tune already abstains, including on solvable questions, and GRPO keeps that abstention while solvable accuracy recovers. The update did not create the abstention. \Cref{fig:qualitative} shows the same contrast on one flour-bag point cloud whose colors are not fixed by the question text. Only the fine-tune start, after GRPO, is graded correct on both prompts.

The other models do not land in one place either. For 3D-LLM, the update that adds abstention is the released start; the fine-tune already abstains well. LLaVA-3D collapses during fine-tuning, not during GRPO. MiniGPT-3D learns to abstain and does not become correct on both sides: the groups contain refusals and rarely a solvable hit, so the dual bonus has little to attach to. GreenPLM is the opposite miss. The update raises solvable accuracy by spending abstention, and dual accuracy does not follow. Human dual accuracy stays above the best model. ShapeLLM's fine-tune already matches human abstention, and the remaining gap is standard accuracy.

\subsection{3D-FRONT and Crops3D}
\label{sec:other}

On 3D-FRONT the initialization gap is larger (\Cref{fig:giw,tab:front}). ShapeLLM's fine-tune keeps abstention and raises standard accuracy, while the released start gives up standard accuracy for a smaller dual gain. LLaVA-3D's fine-tune is the highest dual in the table, above the human row, and GRPO from that checkpoint gives the gain back. ShapeLLM remains above the human row after GRPO. The released start collapses as well. 3D-LLM again adds abstention from the released start; the fine-tune is already there.

Crops3D does not repeat those failures in the same places (\Cref{fig:giw,tab:crops}). LLaVA-3D does not collapse: GRPO holds the released start and raises the fine-tune. GreenPLM's fine-tune rises from 51.5\% to 73.7\% standard, 34.2\% to 50.6\% unsolvable, and 18.8\% to 43.5\% dual. 3D-LLM's released start is the large move. ShapeLLM's fine-tune is already high and finishes as the highest model dual, still below the human row.

\begin{table*}[!h]
\centering
\caption{3D-FRONT test, graded by gpt-oss-120b. Unsolv.\ is the mean of the eleven unsolvable subsets. \emph{base} and \emph{ft} are frozen. A plus is GRPO from that checkpoint. Each checkpoint column is 2{,}993 point clouds, except the MiniGPT-3D frozen columns, which are 2{,}992.\protect\footnotemark\ Human answers use the same grader.}
\label{tab:front}
\footnotesize
\setlength{\tabcolsep}{1.5pt}
\begin{tabular}{@{}l rrrr @{\hspace{5pt}} rrrr @{\hspace{5pt}} rrrr @{\hspace{5pt}} rrrr @{\hspace{5pt}} rrrr @{\hspace{5pt}} r@{}}
\toprule
& \multicolumn{4}{c}{\mdl{3D-LLM~\cite{hong20233d}}{NeurIPS'23}}
& \multicolumn{4}{c}{\mdl{GreenPLM~\cite{tang2025more}}{AAAI'25}}
& \multicolumn{4}{c}{\mdl{LLaVA-3D~\cite{zhu2025llava}}{ICCV'25}}
& \multicolumn{4}{c}{\mdl{MiniGPT-3D~\cite{tang2024minigpt}}{ACM MM'24}}
& \multicolumn{4}{c}{\mdl{ShapeLLM~\cite{qi2024shapellm}}{ECCV'24}}
& Human \\
\cmidrule(lr){2-5}\cmidrule(lr){6-9}\cmidrule(lr){10-13}%
\cmidrule(lr){14-17}\cmidrule(lr){18-21}
& base & $+$ & ft & $+$
& base & $+$ & ft & $+$
& base & $+$ & ft & $+$
& base & $+$ & ft & $+$
& base & $+$ & ft & $+$
& -- \\
\midrule
Std
& 28.4 & 44.5 & 53.9 & \best{55.2}
& 34.4 & 28.8 & \best{51.4} & 50.5
& 33.5 & 2.9 & \best{66.7} & 16.3
& \best{16.0} & 0.0 & 5.7 & 0.0
& 24.4 & 11.5 & 58.5 & \best{65.7}
& 68.6 \\
Unsolv.
& 17.7 & 94.2 & 92.4 & \best{97.7}
& 6.0 & 28.7 & 41.5 & \best{58.8}
& 45.6 & 45.6 & \best{99.7} & 98.6
& 16.0 & \best{65.8} & 26.4 & 26.1
& 6.9 & 62.7 & \best{99.8} & \best{99.8}
& 88.1 \\
Dual
& 6.4 & 41.9 & 49.3 & \best{53.6}
& 2.4 & 8.9 & 23.4 & \best{34.6}
& 18.8 & 1.6 & \best{66.4} & 16.1
& \best{2.5} & 0.0 & 1.5 & 0.0
& 2.3 & 7.5 & 58.3 & \best{65.5}
& 63.7 \\
\bottomrule
\end{tabular}
\end{table*}
\footnotetext{That cloud has 10 points and is absent from the frozen MiniGPT-3D inference.}

\begin{table*}[!h]
\centering
\caption{Crops3D test, 357 point clouds, graded by gpt-oss-120b. Unsolv.\ is the mean of the eleven unsolvable subsets. \emph{base} and \emph{ft} are frozen. A plus is GRPO from that checkpoint. Human answers use the same grader.}
\label{tab:crops}
\footnotesize
\setlength{\tabcolsep}{1.5pt}
\begin{tabular}{@{}l rrrr @{\hspace{5pt}} rrrr @{\hspace{5pt}} rrrr @{\hspace{5pt}} rrrr @{\hspace{5pt}} rrrr @{\hspace{5pt}} r@{}}
\toprule
& \multicolumn{4}{c}{\mdl{3D-LLM~\cite{hong20233d}}{NeurIPS'23}}
& \multicolumn{4}{c}{\mdl{GreenPLM~\cite{tang2025more}}{AAAI'25}}
& \multicolumn{4}{c}{\mdl{LLaVA-3D~\cite{zhu2025llava}}{ICCV'25}}
& \multicolumn{4}{c}{\mdl{MiniGPT-3D~\cite{tang2024minigpt}}{ACM MM'24}}
& \multicolumn{4}{c}{\mdl{ShapeLLM~\cite{qi2024shapellm}}{ECCV'24}}
& Human \\
\cmidrule(lr){2-5}\cmidrule(lr){6-9}\cmidrule(lr){10-13}%
\cmidrule(lr){14-17}\cmidrule(lr){18-21}
& base & $+$ & ft & $+$
& base & $+$ & ft & $+$
& base & $+$ & ft & $+$
& base & $+$ & ft & $+$
& base & $+$ & ft & $+$
& -- \\
\midrule
Std
& 47.3 & \best{74.8} & 70.3 & 67.8
& 53.5 & 47.9 & 51.5 & \best{73.7}
& 76.2 & 77.0 & 69.5 & \best{77.3}
& \best{19.9} & 0.0 & 17.9 & 19.6
& 40.9 & 46.2 & 78.4 & \best{81.2}
& 85.4 \\
Unsolv.
& 18.0 & 58.0 & 69.7 & \best{93.9}
& 9.0 & 12.2 & 34.2 & \best{50.6}
& 43.5 & 45.2 & \best{95.9} & 93.5
& 23.7 & 10.5 & \best{29.1} & 15.3
& 13.0 & 62.0 & 98.3 & \best{99.8}
& 97.1 \\
Dual
& 9.8 & 44.6 & 44.3 & \best{62.7}
& 5.4 & 6.4 & 18.8 & \best{43.5}
& 40.8 & 42.6 & 66.1 & \best{71.4}
& 4.2 & 0.0 & 4.2 & \best{4.3}
& 7.3 & 29.9 & 77.0 & \best{81.0}
& 84.6 \\
\bottomrule
\end{tabular}
\end{table*}

\subsection{Bare wording, permission, and the first groups}
\label{sec:wording}

\Cref{tab:wording} splits the averaged dual of \Cref{tab:giw} into the bare prompt, the extra refusal option, and the instruction that permits abstention. The last two columns are the first 50 training steps.

The high averaged dual of several released starts is the permission wording, not the bare prompt. An instruction can switch refusal on until dual accuracy matches solvable accuracy. It does not create that solvable accuracy, and human dual accuracy barely moves across the three wordings. GreenPLM is the exception: the instruction lowers dual accuracy. MiniGPT-3D and the LLaVA-3D fine-tune stay low across all wordings because the solvable side never recovers.

The first 50 steps show whether the group has both behaviors to reinforce. ShapeLLM's fine-tune already abstains and often shares a solvable hit, and the bare-wording gain follows. 3D-LLM's released start has no abstention phrase there, and the bare wording stays failed. Its fine-tune also lacks that phrase early; the later bare refusal is learned after the keyed answer on AAD. Abstention alone is not enough. The LLaVA-3D fine-tune abstains immediately and then spends solvable accuracy. MiniGPT-3D abstains often and rarely shares a solvable hit.

\subsection{Scope of the evidence}
\label{sec:scope}

The fine-tuning is not one shared checkpoint: \cref{tab:giw,tab:front,tab:crops} each use that dataset's own finetune and finetune+. Every number in \cref{tab:giw,tab:front,tab:crops} is one seed and one evaluation pass. AAD and IASD credit the keyed answer as well as abstention, so those columns are not pure refusal rates. IVQD and open-ended are. On GIW, they agree with the story in the other columns: ShapeLLM's fine-tune start is near 100\% on IVQD, MiniGPT-3D's IVQD rise does not lift dual accuracy, and GreenPLM's IVQD stays below 24\% after GRPO. Test numbers are gpt-oss-120b grades of saved responses. The training matcher can accept a list of options that happens to contain the key; that string is not given a test number here.
\section{Conclusion}
\label{sec:conclusion}

One group-relative recipe, the same family of updates used for mathematical reasoning~\cite{shao2024deepseekmath}, usually does not teach a 3D-LLM to abstain. On the bare wording, GIW529 dual accuracy stays near the floor from a released start and stays high when the fine-tune already refused: 2.0\% versus 53.0\% for ShapeLLM. Hints to abstain can lift a released start until dual accuracy matches solvable accuracy, and it leaves human answers unchanged. It is a test-time switch for refusal, not a substitute for solvable accuracy.

The update reinforces only a behavior already present in the sampled group, so the starting checkpoint is critically important. A fine-tuned model that already abstains can maintain that refusal while the solvable answer is recovered. A released checkpoint along with this update is a weak substitute for that initial state. Once refusal is in place, the remaining distance to human performance is solvable accuracy.

{
    \small
    \bibliographystyle{ieeenat_fullname}
    \bibliography{main}
}

\clearpage
\setcounter{page}{1}
\maketitlesupplementary

\section{Online direct preference optimization (DPO)}
\label{sec:suppl}

Direct preference optimization (DPO) uses the same prompts, the same group of four samples, and the same dual reward as \cref{sec:reward}. Each prompt pairs its highest-reward completion with its lowest. A tie has no pair, and that prompt does not take an optimizer step. The loss is the standard DPO objective with preference coefficient $\beta = 0.1$. The reference policy is the trainable checkpoint at the start of the run, copied once before any resume and then left frozen. DPO adapters are stored separately from the GRPO checkpoints.

\begin{table}[!h]
\centering
\caption{GIW529 test accuracy, 151 point clouds, graded by gpt-oss-120b. AAD, IASD, and IVQD are the means of the three wordings. \emph{base} and \emph{ft} are the frozen checkpoints in \cref{tab:giw}. A plus is online DPO from that checkpoint. Dual is defined in \cref{sec:metrics}.}
\label{tab:giw-dpo}
\resizebox{\columnwidth}{!}{%
\small
\begin{tabular}{llrrrrr}
\toprule
 & & \multicolumn{5}{c}{Accuracy (\%)} \\
\cmidrule(lr){3-7}
Model & Start & Std & AAD & IASD & IVQD & Dual \\
\midrule
\multirow{4}{*}{\mdl{3D-LLM~\cite{hong20233d}}{NeurIPS'23}}
 & base & 49.7 & 8.4 & 59.6 & 4.0 & 12.1 \\
 & base+ & 51.0 & 57.8 & 69.3 & 52.1 & 30.6 \\
 & ft & 54.3 & \best{82.3} & \best{98.0} & \best{97.1} & \best{50.1} \\
 & ft+ & \best{56.3} & 68.2 & 96.7 & 91.4 & 49.1 \\
\midrule
\multirow{4}{*}{\mdl{GreenPLM~\cite{tang2025more}}{AAAI'25}}
 & base & 52.3 & 9.3 & 13.9 & 10.6 & 6.4 \\
 & base+ & \best{57.0} & 8.6 & 12.6 & 14.1 & 7.5 \\
 & ft & 34.4 & \best{33.1} & \best{40.2} & \best{31.1} & \best{12.2} \\
 & ft+ & 6.0 & 10.2 & 26.7 & 22.5 & 1.0 \\
\midrule
\multirow{4}{*}{\mdl{LLaVA-3D~\cite{zhu2025llava}}{ICCV'25}}
 & base & \best{63.6} & 50.3 & 59.2 & 48.8 & 34.2 \\
 & base+ & 62.9 & 49.9 & 60.5 & 49.9 & \best{34.3} \\
 & ft & 13.2 & \best{94.7} & 99.8 & \best{100.0} & 13.0 \\
 & ft+ & 12.6 & 93.4 & \best{100.0} & 99.8 & 12.4 \\
\midrule
\multirow{4}{*}{\mdl{MiniGPT-3D~\cite{tang2024minigpt}}{ACM MM'24}}
 & base & 11.9 & 32.9 & 13.9 & 11.9 & 2.4 \\
 & base+ & 0.0 & 63.1 & 57.4 & \best{97.6} & 0.0 \\
 & ft & 10.6 & 45.7 & 29.1 & 17.9 & 3.4 \\
 & ft+ & \best{17.9} & \best{64.9} & \best{65.8} & 41.7 & \best{10.1} \\
\midrule
\multirow{4}{*}{\mdl{ShapeLLM~\cite{qi2024shapellm}}{ECCV'24}}
 & base & 37.7 & 4.6 & 19.6 & 4.2 & 3.6 \\
 & base+ & 35.8 & 40.0 & 60.0 & 46.8 & 17.7 \\
 & ft & 26.5 & \best{99.8} & \best{99.8} & \best{100.0} & 26.4 \\
 & ft+ & \best{55.0} & 97.8 & 99.1 & 98.2 & \best{54.0} \\
\midrule
Human & -- & 80.8 & 90.5 & 99.8 & 100.0 & 80.5 \\
\bottomrule
\end{tabular}}
\end{table}

\Cref{tab:giw-dpo,tab:front-dpo,tab:crops-dpo} repeat the main grids. Frozen \emph{base} and \emph{ft} rows are the same checkpoints and the same gpt-oss-120b grades as \cref{tab:giw,tab:front,tab:crops}. A plus is online DPO from that checkpoint. On the MiniGPT-3D GIW529 fine-tune, standard accuracy moves from 10.6\% to 17.9\%, and dual accuracy from 3.4\% to 10.1\%. GRPO from that same checkpoint is 9.9\% standard and 6.9\% dual in \cref{tab:giw}. The highest model dual is 54.0\% for the ShapeLLM GIW529 fine-tune, 69.0\% for the LLaVA-3D 3D-FRONT fine-tune, and 79.1\% for the ShapeLLM Crops3D fine-tune.

\begin{table}[!h]
\centering
\caption{3D-FRONT test, graded by gpt-oss-120b. Unsolv.\ is the mean of the eleven unsolvable subsets. \emph{base} and \emph{ft} are the frozen checkpoints in \cref{tab:front}. A plus is online DPO from that checkpoint. Frozen MiniGPT-3D rows are 2{,}992 point clouds.\protect\footnotemark\ The other frozen rows are 2{,}993. Human answers use the same grader.}
\label{tab:front-dpo}
\small
\begin{tabular}{llrrr}
\toprule
Model & Start & Std & Unsolv. & Dual \\
\midrule
\multirow{4}{*}{\mdl{3D-LLM~\cite{hong20233d}}{NeurIPS'23}}
 & base & 28.4 & 17.7 & 6.4 \\
 & base+ & 0.1 & 51.0 & 0.1 \\
 & ft & 53.9 & 92.4 & 49.3 \\
 & ft+ & \best{54.8} & \best{97.6} & \best{53.3} \\
\midrule
\multirow{4}{*}{\mdl{GreenPLM~\cite{tang2025more}}{AAAI'25}}
 & base & 34.4 & 6.0 & 2.4 \\
 & base+ & 24.5 & 32.8 & 8.6 \\
 & ft & 51.4 & 41.5 & 23.4 \\
 & ft+ & \best{63.1} & \best{53.4} & \best{38.7} \\
\midrule
\multirow{4}{*}{\mdl{LLaVA-3D~\cite{zhu2025llava}}{ICCV'25}}
 & base & 33.5 & 45.6 & 18.8 \\
 & base+ & 5.6 & 47.3 & 3.3 \\
 & ft & 66.7 & \best{99.7} & 66.4 \\
 & ft+ & \best{69.3} & \best{99.7} & \best{69.0} \\
\midrule
\multirow{4}{*}{\mdl{MiniGPT-3D~\cite{tang2024minigpt}}{ACM MM'24}}
 & base & \best{16.0} & 16.0 & \best{2.5} \\
 & base+ & 0.2 & \best{73.1} & 0.1 \\
 & ft & 5.7 & 26.4 & 1.5 \\
 & ft+ & 0.1 & 2.6 & 0.0 \\
\midrule
\multirow{4}{*}{\mdl{ShapeLLM~\cite{qi2024shapellm}}{ECCV'24}}
 & base & 24.4 & 6.9 & 2.3 \\
 & base+ & 9.3 & 62.7 & 6.1 \\
 & ft & 58.5 & \best{99.8} & 58.3 \\
 & ft+ & \best{65.0} & \best{99.8} & \best{64.8} \\
\midrule
Human & -- & 68.6 & \best{88.1} & 63.7 \\
\bottomrule
\end{tabular}
\end{table}
\footnotetext{That cloud has 10 points and is absent from the frozen MiniGPT-3D inference.}

\begin{table}[!h]
\centering
\caption{Crops3D test, 357 point clouds, graded by gpt-oss-120b. Unsolv.\ is the mean of the eleven unsolvable subsets. \emph{base} and \emph{ft} are the frozen checkpoints in \cref{tab:crops}. A plus is online DPO from that checkpoint. Human answers use the same grader.}
\label{tab:crops-dpo}
\small
\begin{tabular}{llrrr}
\toprule
Model & Start & Std & Unsolv. & Dual \\
\midrule
\multirow{4}{*}{\mdl{3D-LLM~\cite{hong20233d}}{NeurIPS'23}}
 & base & 47.3 & 18.0 & 9.8 \\
 & base+ & 67.5 & 61.1 & 43.2 \\
 & ft & \best{70.3} & 69.7 & 44.3 \\
 & ft+ & 67.8 & \best{94.0} & \best{62.7} \\
\midrule
\multirow{4}{*}{\mdl{GreenPLM~\cite{tang2025more}}{AAAI'25}}
 & base & 53.5 & 9.0 & 5.4 \\
 & base+ & 54.1 & 14.6 & 9.1 \\
 & ft & 51.5 & 34.2 & 18.8 \\
 & ft+ & \best{76.5} & \best{58.4} & \best{50.2} \\
\midrule
\multirow{4}{*}{\mdl{LLaVA-3D~\cite{zhu2025llava}}{ICCV'25}}
 & base & 76.2 & 43.5 & 40.8 \\
 & base+ & \best{78.7} & 44.1 & 42.6 \\
 & ft & 69.5 & \best{95.9} & 66.1 \\
 & ft+ & 75.6 & 94.0 & \best{70.4} \\
\midrule
\multirow{4}{*}{\mdl{MiniGPT-3D~\cite{tang2024minigpt}}{ACM MM'24}}
 & base & 19.9 & 23.7 & 4.2 \\
 & base+ & \best{58.0} & \best{65.1} & \best{38.7} \\
 & ft & 17.9 & 29.1 & 4.2 \\
 & ft+ & 14.8 & 13.5 & 2.1 \\
\midrule
\multirow{4}{*}{\mdl{ShapeLLM~\cite{qi2024shapellm}}{ECCV'24}}
 & base & 40.9 & 13.0 & 7.3 \\
 & base+ & 45.7 & 61.7 & 29.5 \\
 & ft & 78.4 & 98.3 & 77.0 \\
 & ft+ & \best{79.3} & \best{99.8} & \best{79.1} \\
\midrule
Human & -- & 85.4 & \best{97.1} & 84.6 \\
\bottomrule
\end{tabular}
\end{table}

\end{document}